\documentclass[10pt,twocolumn,letterpaper]{article}

\usepackage[pagenumbers]{arxivstyle}

\usepackage{multirow}
\usepackage{makecell}
\usepackage{tabularx}
\usepackage{placeins}
\usepackage{afterpage}
\newcommand{\best}[1]{\textbf{#1}}
\newcommand{\second}[1]{\underline{#1}}
\newcommand{\improved}[2]{\best{#1$^{\scriptscriptstyle\uparrow#2}$}}
\newcolumntype{Y}{>{\centering\arraybackslash}X}
\newcolumntype{N}{>{\hsize=.94\hsize\linewidth=\hsize\centering\arraybackslash}X}
\newcolumntype{Z}{>{\hsize=1.39\hsize\linewidth=\hsize\centering\arraybackslash}X}

\makeatletter
\@ifpackageloaded{lineno}{%
  \@ifpackagelater{lineno}{2022/07/29}{%
    \renewcommand*{\linenomathpatch}[1]{}%
    \renewcommand*{\linenomathpatchAMS}[1]{}%
  }{}%
}{}%
\makeatother

\makeatletter
\IfFormatAtLeastTF{2025-06-01}{%
  \IfFormatAtLeastTF{2026-06-01}{}{%
    \AtBeginDocument{%
      \@ifpackageloaded{lineno}{%
        \RemoveFromHook{build/column/before}[lineno]%
        \def\@LN@makecol{%
          \@LN@orig@makecol
          \setbox\@outputbox\vbox{%
            \boxmaxdepth\@maxdepth
            \protected@write\@auxout{}{%
              \string\def\string\@LN@column{\if@firstcolumn1\else2\fi}%
            }%
            \box\@outputbox
          }%
        }%
      }{}%
    }%
  }%
}{}
\makeatother

\definecolor{arxivblue}{rgb}{0.21,0.49,0.74}
\usepackage[breaklinks,colorlinks,allcolors=arxivblue]{hyperref}
\hypersetup{
  pdftitle={Geo-Omni: Global Context-Awareness for Geometrically Consistent Omnidirectional Stereo Matching},
  pdfauthor={Yuzhou Wang, Junda Cheng, Teng Chen, Yuechuan Pu, Hanrui Cheng, Qiqian Xu, Wenjing Liao, Yuecheng Liu, Xin Yang},
  pdfsubject={Omnidirectional stereo matching and geometric depth estimation},
  pdfkeywords={omnidirectional stereo matching, spherical sweeping, global context, depth estimation, geometric consistency}
}

\title{Geo-Omni: Global Context-Awareness for Geometrically Consistent Omnidirectional Stereo Matching}

\author{
Yuzhou Wang$^{1,*}$ \quad Junda Cheng$^{2,*}$ \quad Teng Chen$^{3}$ \quad Yuechuan Pu$^{3}$\\
Hanrui Cheng$^{1}$ \quad Qiqian Xu$^{1}$ \quad Wenjing Liao$^{1}$ \quad Yuecheng Liu$^{1}$ \quad Xin Yang$^{1,\dagger}$\\
{\small $^{1}$Huazhong University of Science and Technology \quad $^{2}$The Hong Kong University of Science and Technology}\\
{\small $^{3}$Xiaomi EV}\\
{\small $^{*}$Equal contribution \quad $^{\dagger}$Corresponding author}
}

\begin{document}
\maketitle
% !TeX root = ../main.tex

\begin{abstract}
Omnidirectional stereo matching provides full-surround $360^\circ$ depth perception, which is essential for autonomous driving, robotics, and drone navigation. Existing methods mainly rely on spherical sweeping followed by local cost aggregation with 3D CNNs or convolutional GRUs. However, wide-baseline omnidirectional systems suffer from severe occlusions and ambiguities caused by multiple candidate matches, making reliable depth estimation difficult through local geometric modeling alone. In this paper, we propose Geo-Omni, which introduces a Multi-Level Global Context-Awareness (MGC) module to aggregate long-range, geometrically consistent context across spherical views, yielding globally contextualized representations. Building upon this representation, a dual-evidence recurrent refinement mechanism jointly leverages multi-view consistency evidence derived from geometry-enhanced features and complementary global and local contextual cues for progressive depth estimation. This unified design improves depth coherence in occluded and ambiguous regions. Experiments on five benchmarks demonstrate state-of-the-art accuracy and strong zero-shot generalization.
\end{abstract}

% !TeX root = ../main.tex

\section{Introduction}
\label{sec:intro}

Omnidirectional depth sensing aims to recover dense depth from panoramic multi-camera systems, providing full-surround 3D perception. Such comprehensive environmental understanding is essential for safety-critical applications--ike autonomous driving, robotics, and drone navigation--here accurate depth must be maintained across a wide field of view. Compared with LiDARs~\cite{lv2019revolution, liao2022kitti} or multiple stereo camera rigs~\cite{wang2012stereo, wang2020360sd, li2022mode}, solutions using a small number of fisheye cameras for omnidirectional stereo matching (OSM) can achieve dense depth sensing with lower system cost and complexity, making them increasingly practical for omnidirectional 3D perception. With the rapid advancement of deep learning, learning-based approaches~\cite{sweepnet, omnimvs, S-omnimvs, fastomnimvs, li2024recurrent, pulling2024geometry, OmniStereo} have become the mainstream solution for omnidirectional stereo matching (OSM). Following the classic deep learning pipeline of stereo matching~\cite{psmnet, gwcnet, cascade, raft-stereo} and multi-view stereo~\cite{mvsnet, long2021multi, itermvs, mvs2d, mvsformer, afnet}, most existing OSM approaches simply replace planar sweeping or homography warping with spherical sweeping~\cite{sweepnet, omnimvs} to construct the cost volume, while keeping the remaining stages--eature extraction, cost aggregation, and depth regression--argely unchanged.

\begin{figure}[t]
\centering
{\includegraphics[width=1.0\linewidth]{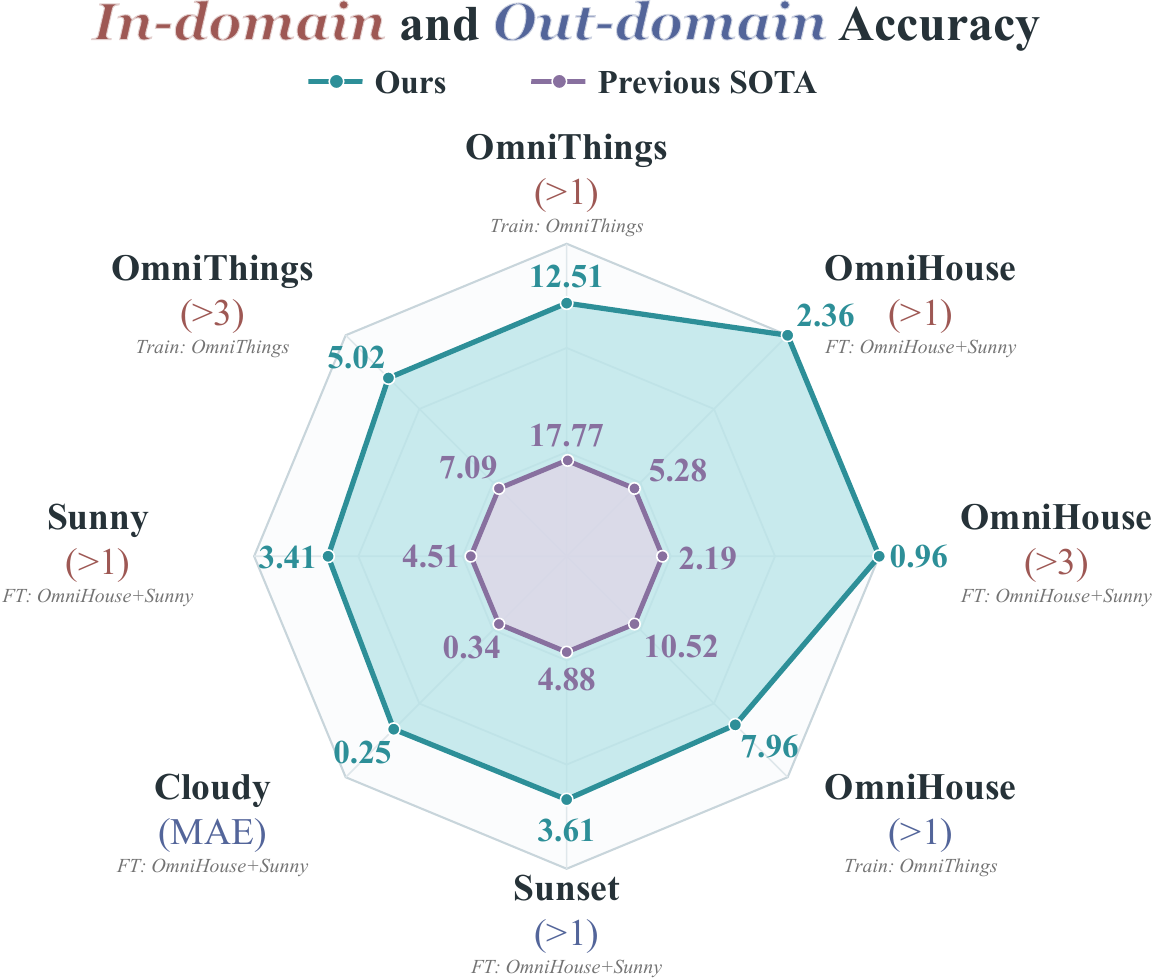}}
\caption{Geo-Omni vs. previous SOTA on in-domain and out-domain performance across five benchmarks.}\label{fig:teaser}
\end{figure}

\begin{figure}[t]
\centering
{\includegraphics[width=1.0\linewidth]{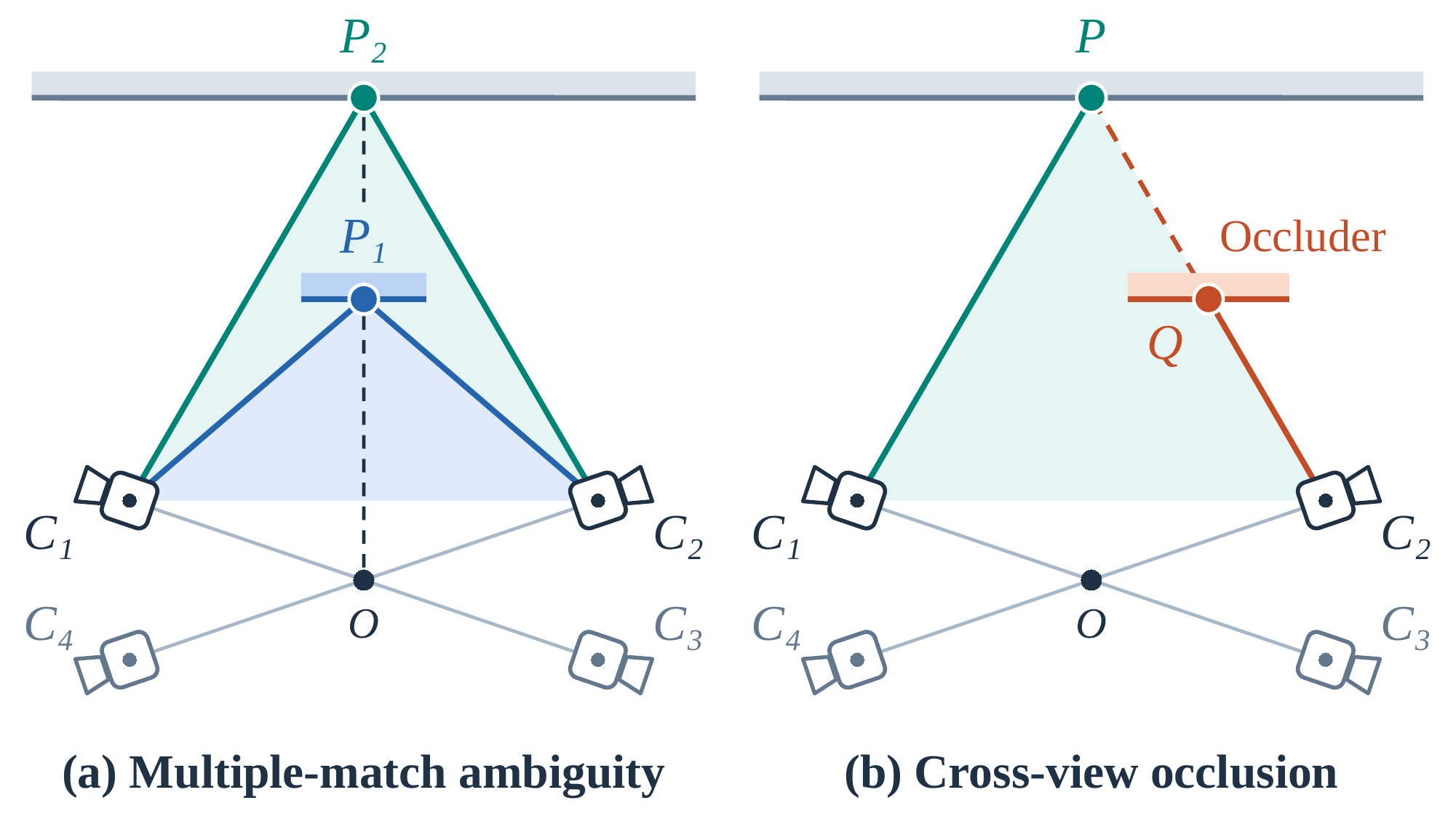}}
\caption{Occlusions and multiple-match ambiguities make it challenging to effectively fuse multi-view features locally.}\label{fig:geo_ambiguity}
\end{figure}

Although current OSM methods~\cite{omnimvs, omnimvs2, romnistereo, OmniStereo} based on fisheye images have achieved remarkable progress, they still fall short of the impressive accuracy observed in pinhole-camera stereo setups. This gap arises from the intrinsic challenges of wide-baseline omnidirectional systems: 1) occlusions become more frequent and heavier; 2) complex geometric constraints lead to multiple valid matches for a single ray; and 3) fisheye and omnidirectional distortions further complicate the correspondence search. A series of methods have been proposed to address these challenges. OmniMVS~\cite{omnimvs} replaces the semi-global matching (SGM) module~\cite{sgm} in SweepNet~\cite{sweepnet} with a 3D convolutional encoder--ecoder block to achieve more effective context propagation during cost aggregation. S-OmniMVS~\cite{S-omnimvs} introduces additional modules in both feature extraction and cost aggregation to enhance robustness against fisheye distortions. RomniStereo~\cite{romnistereo}, on the other hand, employs a 2D recurrent update module to further improve cost aggregation performance. However, relying solely on local geometric aggregation with 3D CNNs or GRUs~\cite{raft, raft-stereo} remains fundamentally limited and cannot fully resolve these issues. As illustrated in Fig.~\ref{fig:geo_ambiguity}, the lack of global contextual awareness under severe occlusions and multiple-match ambiguities inevitably causes significant depth uncertainty and inconsistency, as local aggregation alone cannot capture the holistic geometric relationships needed for reliable omnidirectional depth estimation.

To address these challenges, we present Geo-Omni, a global context-aware omnidirectional stereo matching framework. Its Multi-Level Global Context-Awareness (MGC) module constructs globally contextualized spherical representations through hierarchical camera-aware reasoning. Dense spatial-depth attention captures long-range dependencies at multiple compact scales, while coarse-to-fine context propagation integrates information across the spherical volume. Rather than collapsing the four views into a pseudo reference--target pair, Geo-Omni preserves their symmetric representation and derives two complementary forms of evidence from the MGC pathway. Geometry-enhanced matching evidence provides a multi-view consistency cost for reliable initialization and local lookup, while global--local context evidence combines features before and after MGC to condition hierarchical recurrent updates. This dual-evidence design improves depth coherence under wide-baseline ambiguity and severe occlusion.

We conduct extensive experiments on five commonly used omnidirectional stereo benchmarks. Geo-Omni consistently outperforms previous state-of-the-art methods by a large margin while demonstrating outstanding zero-shot generalization capabilities.
Our main contributions can be summarized as follows:
\begin{itemize}
    \item We present Geo-Omni, a novel omnidirectional stereo framework that effectively addresses severe occlusions and multiple-match ambiguities inherent to wide-baseline omnidirectional systems.

    \item We design a Multi-Level Global Context-Awareness Module that captures long-range spatial-depth dependencies and integrates camera-aware context across hierarchical spherical representations.

    \item We introduce dual-evidence recurrent refinement, which couples a symmetric multi-view consistency cost on MGC-enhanced features with global-local context conditioning for reliable initialization and coarse-to-fine iterative updates.

    \item We evaluate Geo-Omni on five challenging omnidirectional stereo benchmarks, achieving new state-of-the-art performance and strong zero-shot generalization, demonstrating the effectiveness and scalability of our approach.

\end{itemize}

% !TeX root = ../main.tex

\section{Related Work}
\label{sec:related_work}

\begin{figure*}[t]
    \centering
    \includegraphics[width=1.0\linewidth]{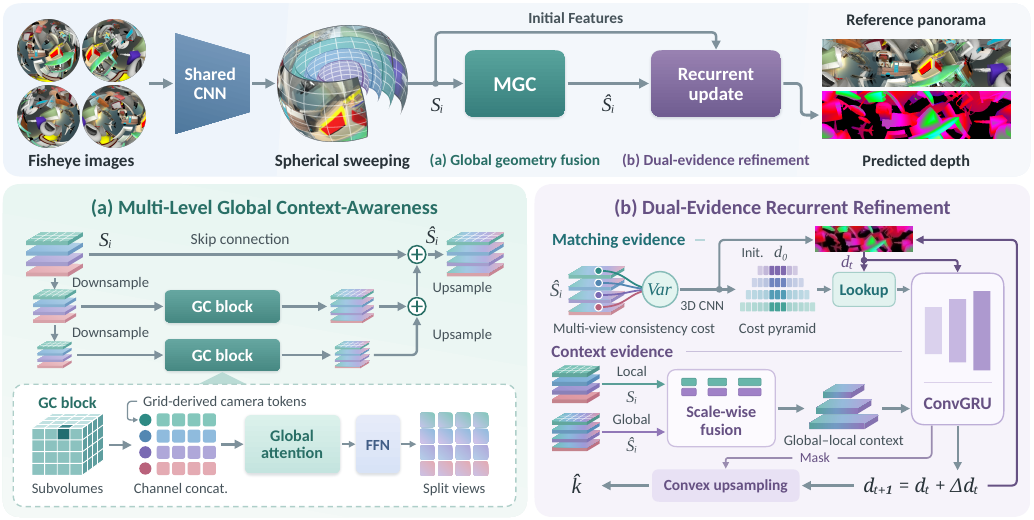}
    \caption{Overview of Geo-Omni. MGC combines dense spatial-depth reasoning with hierarchical context propagation to construct globally contextualized multi-view features, while dual-evidence recurrent refinement jointly leverages multi-view consistency and global-local context for progressive depth estimation.}
    \label{fig:network}
\end{figure*}

\subsection{Pinhole Stereo Matching}

Deep learning has greatly advanced stereo and multi-view stereo estimation with pinhole cameras, typically following a four-stage pipeline: feature extraction, cost volume construction, cost aggregation, and depth regression. Early works~\cite{psmnet, mvsnet} build the cost volume via feature similarity and aggregate it using 3D CNNs. Subsequent methods~\cite{acvnet, coatrsnet, edgestereo, mcstereo, banet, regionsep} enhance feature representation and cost aggregation to improve depth accuracy. With the success of~\cite{raft}, iterative refinement methods~\cite{raft-stereo, igev, itermvs} employing ConvGRUs have become mainstream, achieving state-of-the-art in both accuracy and efficiency. Recently, inspired by large monocular depth models~\cite{depthanything, depthanythingV2, moge, depthpro, gemdepth}, hybrid approaches~\cite{foundationstereo, monSter, monsterpp, defom, afnet, mvsanywhere, romeo} integrate monocular priors into stereo or MVS frameworks, substantially boosting both precision and generalization. However, directly extending pinhole-based paradigms to omnidirectional setups remains challenging due to severe fisheye distortions, frequent occlusions, and the lack of a unified reference view.

\subsection{Omnidirectional Stereo Matching}
Existing Omnidirectional Stereo Matching approaches can be broadly categorized into epipolarity-based reconstruction~\cite{OmniStereo, omnividar, li2024real} and spherical sweeping--ased~\cite{sweepnet, omnimvs, omnimvs2, romnistereo} methods. The former extends epipolar geometry to fisheye domains but often suffers from depth discontinuities and mapping-induced errors during multi-view fusion. Therefore, spherical sweeping--ased strategies have become the mainstream solution, and our discussion primarily focuses on this line of research.

Inspired by pinhole stereo methods, recent research has extended deep learning to omnidirectional stereo matching (OSM). SweepNet~\cite{sweepnet} first introduced spherical sweeping to construct cost volumes and employed SGM~\cite{sgm} for regularization. Building on this idea, OmniMVS~\cite{omnimvs} and OmniMVS+~\cite{omnimvs2} replaced SGM with 3D CNNs for enhanced contextual reasoning, while S-OmniMVS~\cite{S-omnimvs} improved feature aggregation to better handle fisheye distortions. Fast-OmniMVS~\cite{fastomnimvs} optimized the framework for real-time inference, and RomniStereo~\cite{romnistereo}, inspired by RAFT~\cite{raft}, introduced iterative 2D recurrent updates for cost aggregation. More recently, MDP-Omni~\cite{mdpomni} introduced a parameter-free multimodal depth prior for distance-candidate sampling. Despite these advances, existing methods still rely on locally constrained 3D CNNs or GRUs, which struggle to model global geometric consistency under wide baselines, severe occlusions, and multiple valid matches per ray--esulting in depth ambiguities and discontinuities. In contrast, our Geo-Omni introduces a global-context-aware architecture that explicitly models long-range geometric dependencies and adaptively fuses cues from multiple viewpoints, achieving more accurate, robust, and globally coherent depth estimation across complex panoramic scenes.

% !TeX root = ../main.tex

\begin{figure*}[t]
\centering
\includegraphics[width=1.0\linewidth]{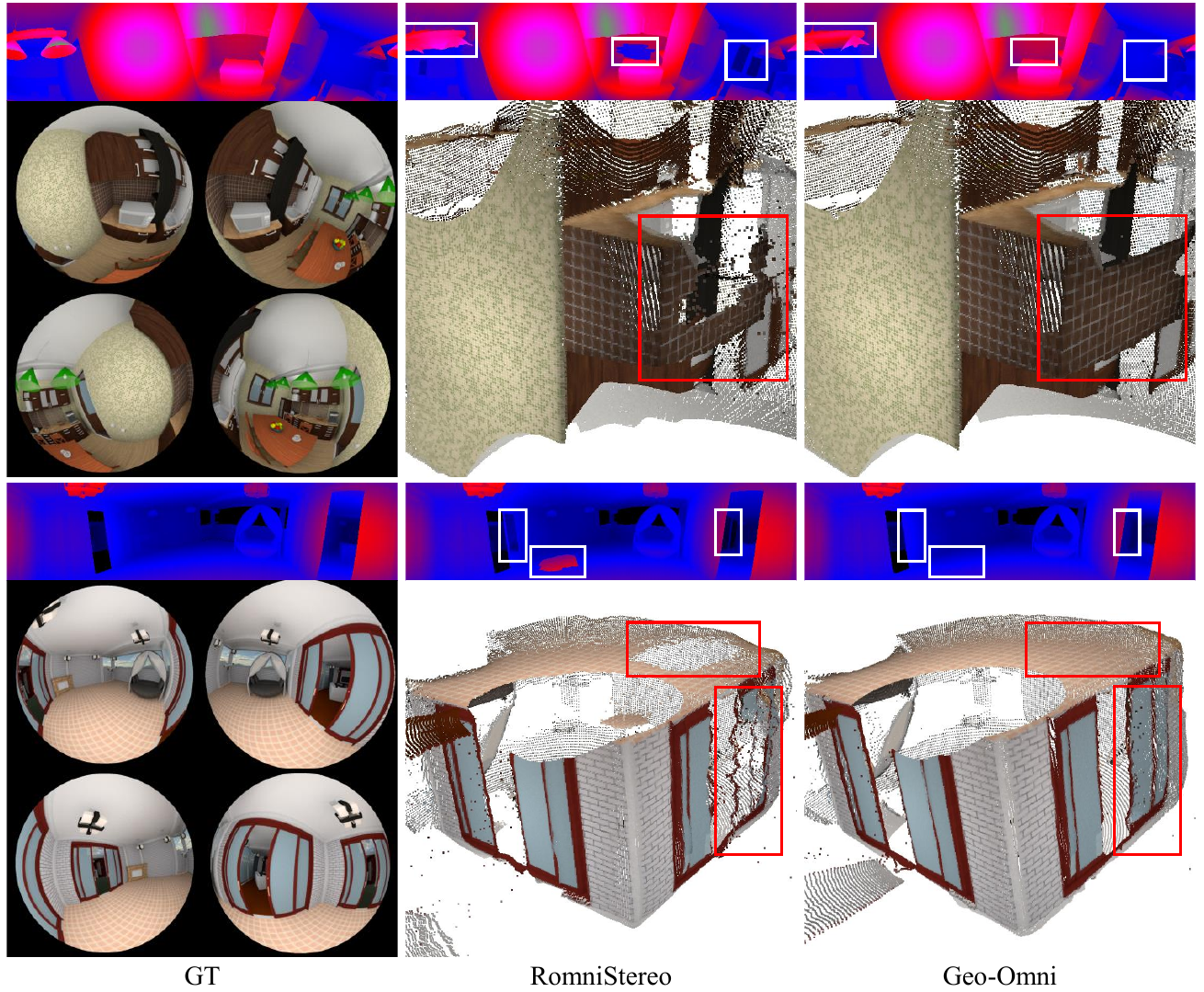}
\caption{Depth and point-cloud generalization comparison on OmniHouse. Geo-Omni preserves more coherent structures than the baseline, particularly in heavily occluded and distortion-prone regions.}
\label{fig:comparison_on_house}
\end{figure*}

\section{Method}
\label{sec:method}

As shown in Fig.~\ref{fig:network}, Geo-Omni comprises three stages: 1) feature extraction and spherical sweeping to construct view-aligned spherical volumes, 2) the Multi-Level Global Context-Awareness (MGC) module for hierarchical global-context reasoning, and 3) dual-evidence recurrent refinement for final depth prediction.

\subsection{Feature Extraction and Spherical Sweeping}

We extract features from the four fisheye images using a shared 2D backbone, as in prior OSM methods~\cite{omnimvs, romnistereo}. Spherical sweeping then projects these features onto $N$ concentric spheres centered at the camera-rig origin. Let $\bar{\mathbf{p}}(\theta,\phi)$ denote the unit ray associated with spherical direction $(\theta,\phi)$. For camera $i$, the sampling grid at inverse-depth hypothesis $d_n$ is
\begin{equation}
G_i(\theta,\phi,n)=\Pi_i\left(\bar{\mathbf{p}}(\theta,\phi)/d_n\right),
\end{equation}
where $\Pi_i$ maps a rig-centered 3D point to normalized fisheye image coordinates using the calibrated rig-to-camera transformation and fisheye projection. Bilinear sampling with $G_i$ yields the view-aligned spherical feature volume $\mathcal{S}_i(\theta,\phi,n)$, shown as Initial Features in Fig.~\ref{fig:network}.

\afterpage{%
\begin{figure*}[t]
\centering
\includegraphics[width=1.0\linewidth]{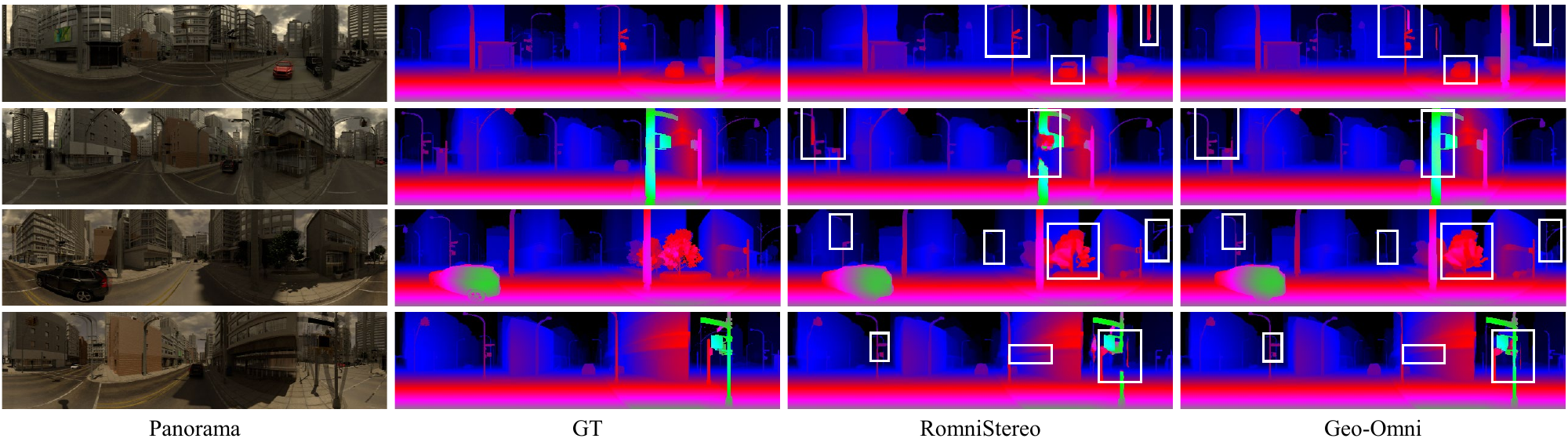}
\caption{Zero-shot generalization comparison on Cloudy (top two rows) and Sunny (bottom two rows).}
\label{fig:generalization}
\end{figure*}

\begin{figure*}[t]
\centering
{\includegraphics[width=1.0\linewidth]{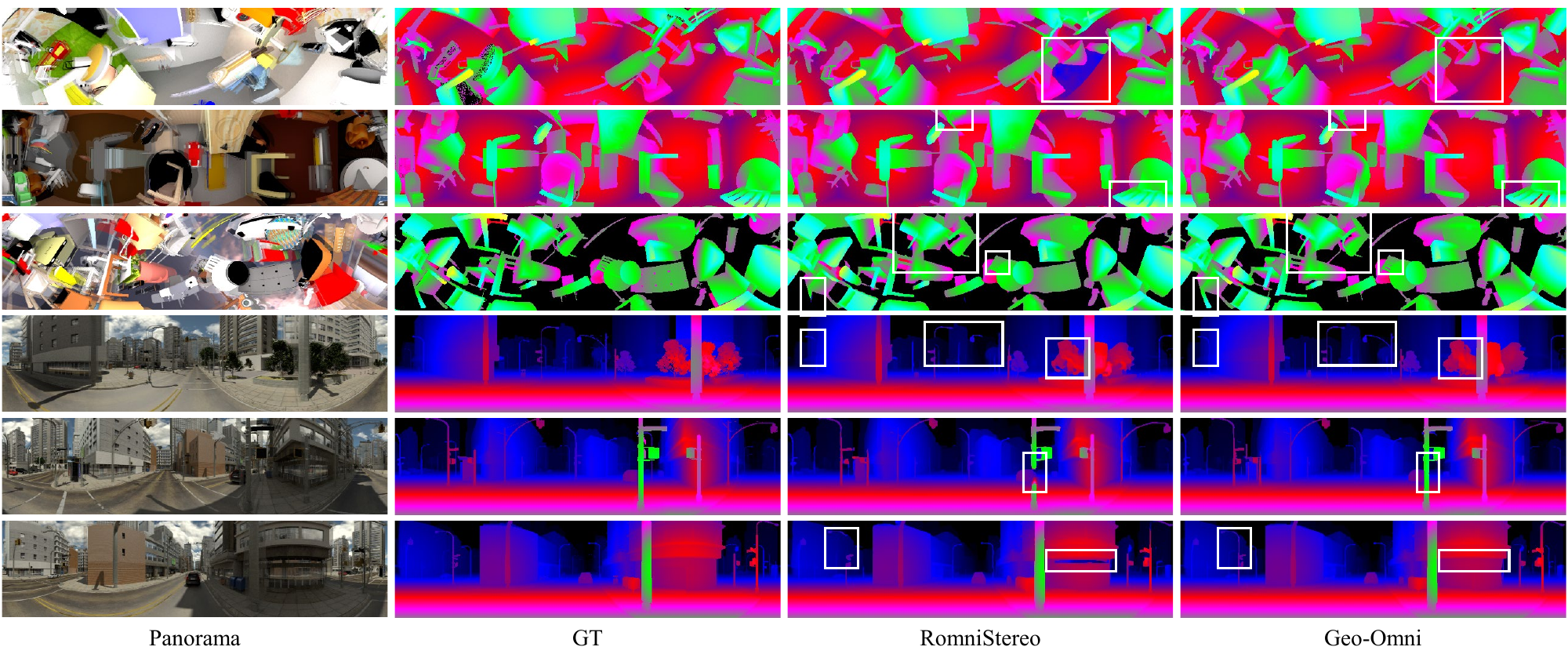}}
\caption{Qualitative results on OmniThings (top three rows) and Sunny (bottom three rows).}
\label{fig:qualitative}
\end{figure*}
}

\subsection{Multi-Level Global Context-Awareness}
\label{sec:mgc}

MGC overcomes the locality of conventional cost aggregation by jointly reasoning over spatial, depth, and camera dimensions through multi-level feature volumes, camera tokens, and hierarchical global geometry fusion.

\paragraph{Multi-level feature volume construction.}
Starting from the original-resolution spherical feature \(\mathcal{S}_i^{(0)}\), two stride-2 3D convolutions construct a compact feature hierarchy. Dense attention is applied at the two downsampled scales, while a skip connection preserves the original-resolution volume.
At each scale \(s\in\{1,2\}\), the volume is partitioned into four segments along each spatial-depth dimension, yielding \(4^3\) non-overlapping 3D subvolumes. Each subvolume is flattened into geometry tokens \(T_i^{(s)}\) of sequence length \(L_s=h_sw_sd_s\). After attention, the contextualized subvolumes are reassembled into complete spherical layouts for hierarchical propagation.

\paragraph{Camera token embedding.}
Camera-aware tokens are derived from the view-specific spherical-sweeping grids. Each grid records the normalized fisheye coordinates of spherical spatial-depth samples and is determined by the corresponding camera's intrinsics, extrinsics, and projection model. A lightweight 3D encoder compresses each grid into a \(4^3\) layout aligned with the feature subvolumes, producing one geometric token \(\mathrm{cam}_i^{(s)}\) per subvolume to guide cross-view fusion.
These tokens serve as geometric anchors, encoding viewpoint identity and camera calibration to guide multi-view fusion.

\paragraph{Global geometry fusion.}
At each scale, the camera token is prepended to its geometry sequence, and the four view sequences are concatenated along the channel dimension before attention:
\begin{equation}
\widetilde{\mathcal{Q}}^{(s)}
= \mathrm{AttnStack}^{(n_s)}
\left(
\mathrm{Cat}_{\mathrm{ch}}
\left\{\left[\mathrm{cam}_i^{(s)};T_i^{(s)}\right]\right\}_{i=1}^{4}
\right).
\end{equation}
Here, the bracket denotes sequence concatenation. The enhanced subvolumes are reassembled and hierarchically fused into globally contextualized features $\widehat{\mathcal{S}}_i$ for matching and recurrent context encoding.

\begin{figure*}[t]
\centering
\includegraphics[width=1.0\linewidth]{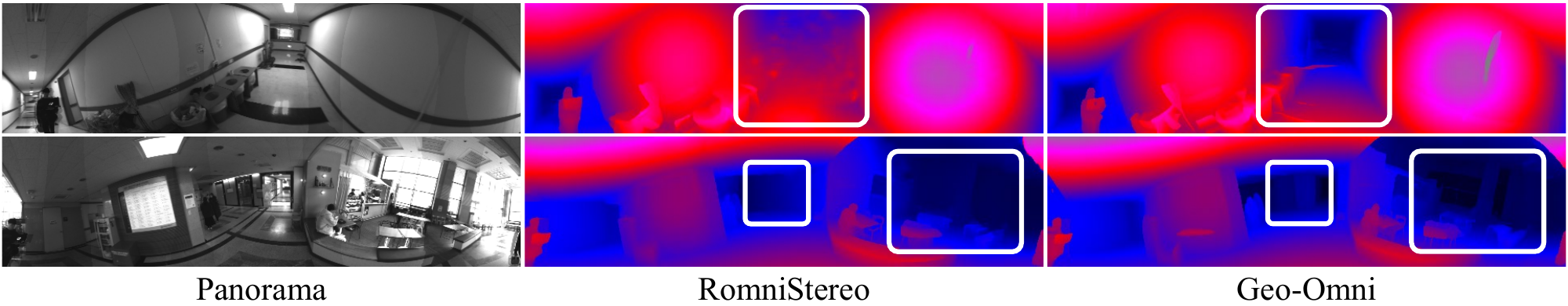}
\caption{Sim-to-Real Generalization on OmniMVS. Both models are trained only on synthetic data and directly applied to real-world scenes. Geo-Omni exhibits superior structural preservation compared to RomniStereo.}
\label{fig:real}
\end{figure*}

\begin{table*}[!t]
\centering
{
\small
\renewcommand{\arraystretch}{1.08}
\setlength{\tabcolsep}{1.5pt}
\begin{tabular}{l|cc|c|c|ccccc|c}
\toprule

\multirow{3}{*}{Model} &\multicolumn{2}{c|}{MGC Module} &\multirow{3}{*}{\makecell{Matching\\Evidence}} &\multirow{3}{*}{\makecell{Context\\Evidence}} &\multirow{3}{*}{$>1$}&\multirow{3}{*}{$>3$} &\multirow{3}{*}{$>5$} &\multirow{3}{*}{MAE} &\multirow{3}{*}{RMSE} &\multirow{3}{*}{\makecell{Run-time\\(s)}} \\
\cline{2-3}
& Camera & Multi-level &  &  &  &  & & & &\\
& Token & Fusion &  &  &  & & &  & & \\
\hline

Baseline~\cite{romnistereo}  & $\times$ & $\times$ & Corr. & Ref. &  17.77 & 7.52 & 5.00 & 1.22 & 3.90 & \best{0.10} \\
MGC (w/o Camera token) & $\times$  & $\checkmark$ & Corr. & Ref. & 14.15 & 5.76 & 3.81 & 0.99 & 3.67 & \second{0.18} \\
MGC (w/o Multi level)  & $\checkmark$ & $\times$  & Corr. & Ref. & 14.40 & 5.79 & 3.80 & 0.98 & 3.39 & 0.24 \\
MGC                    & $\checkmark$ & $\checkmark$ & Corr. & Ref. & 13.76 & 5.58 & 3.72 & 0.97 & 3.40 & \second{0.18} \\
MGC-Var.               & $\checkmark$ & $\checkmark$ & Var.    & Ref. & \second{13.17} & \second{5.52} & \second{3.66} & \second{0.94} & \second{3.36} & \second{0.18} \\
Full model              & $\checkmark$ & $\checkmark$ & Var.    & Dual  & \best{12.51} & \best{5.02} & \best{3.38} & \best{0.91} & \best{3.31} & 0.20 \\ \hline

\end{tabular}
}
\caption{Ablation study of the effectiveness of proposed modules on the OmniThings test set. Best results are shown in boldface, and second-best results are underlined.}
\label{tab:ablation_study}
\end{table*}

\begin{table}[t]
\centering
{
\small
\renewcommand{\arraystretch}{1.08}
\setlength{\tabcolsep}{1.0pt}
\begin{tabular}{@{}lccccc|c|c@{}}
\toprule
\multirow{2}{*}{Model} &\multirow{2}{*}{$>1$} & \multirow{2}{*}{$>3$} & \multirow{2}{*}{$>5$} & \multirow{2}{*}{MAE} & \multirow{2}{*}{RMSE} & \multirow{2}{*}{\makecell{Avg.\\error}} & \multirow{2}{*}{\makecell{Run-time\\(s)}} \\
& & & & & & &  \\
\hline

Baseline~\cite{romnistereo} & 17.77 & 7.52 & 5.00 & 1.22 & 3.90 & 7.08 & \best{0.10} \\  \hline
Geo-Omni-mini                      & 15.30 & 6.52 & 4.36 & 1.08 & 3.68 & 6.19 & \best{0.10} \\
Geo-Omni                           & \second{12.51} & \second{5.02} & \second{3.38} & \second{0.91} & \second{3.31} & \second{5.03} & \second{0.20} \\
Geo-Omni-plus                      & \best{11.24} & \best{4.82} & \best{3.30} & \best{0.86} & \best{3.27} & \best{4.70} & 0.31 \\ \hline

\end{tabular}
}
\caption{Accuracy--fficiency trade-off analysis on OmniThings.}
\label{tab:efficiency}
\end{table}

\begin{table*}[!t]
\centering
{
\small
\renewcommand{\arraystretch}{1.04}
\setlength{\tabcolsep}{1.0pt}
\begin{tabularx}{\textwidth}{@{}c|*{5}{Y}|*{5}{Y}@{}}
\toprule
\multirow{2}{*}{Model} &
\multicolumn{5}{c|}{OmniThings} &
\multicolumn{5}{c}{OmniHouse} \\ \cline{2-11}
 & \textgreater{}1$\downarrow$ & \textgreater{}3$\downarrow$ & \textgreater{}5$\downarrow$ & MAE$\downarrow$ & RMSE$\downarrow$ & \textgreater{}1$\downarrow$ & \textgreater{}3$\downarrow$ & \textgreater{}5$\downarrow$ & MAE$\downarrow$ & RMSE$\downarrow$ \\ \hline

\multicolumn{11}{c}{\textbf{Trained on OmniThings only}} \\ \hline
OmniMVS~\cite{omnimvs} & 47.72 & 15.12 & 8.91 & 2.40 & 5.27 & 30.53 & 10.29 & 6.27 & 1.72 & 4.05 \\
S-OmniMVS~\cite{S-omnimvs} & 28.03 & 10.40 & 6.33 & 1.48 & 3.68 & 18.86 & 8.05 & 4.90 & 1.06 & 2.41 \\
OmniMVS$^{+}$~\cite{omnimvs2} & 20.70 & 8.18 & 5.49 & 1.37 & 4.11 & 19.89 & 5.89 & 3.99 & 1.30 & 2.64 \\
MDP-Omni~\cite{mdpomni} & 18.37 & 7.09 & 4.59 & 1.20 & 3.79 & 17.13 & 7.20 & 4.68 & 1.16 & 2.62 \\
RomniStereo$_{32}$~\cite{romnistereo} & 20.42 & 8.49 & 5.81 & 1.39 & 4.22 & 12.13 & 4.73 & 3.02 & 0.80 & 1.85 \\
RomniStereo$_{64}$~\cite{romnistereo} & 17.77 & 7.52 & 5.00 & 1.22 & 3.90 & \second{10.52} & \second{4.05} & \best{2.69} & \second{0.74} & \second{1.73} \\
Geo-Omni$_{32}$ (Ours) & \second{14.42} & \second{5.77} & \second{3.88} & \second{1.03} & \second{3.56} & 10.92 & 4.66 & 3.21 & 0.83 & 2.01 \\
Geo-Omni$_{64}$ (Ours) & \best{12.51} & \best{5.02} & \best{3.38} & \best{0.91} & \best{3.31} & \best{7.96} & \best{3.66} & \second{2.82} & \best{0.73} & \best{1.67} \\ \hline

\multicolumn{11}{c}{\textbf{Finetuned on OmniHouse}} \\ \hline
RomniStereo$^{*}_{32}$~\cite{romnistereo} & 31.96 & 16.40 & 11.33 & 2.53 & 6.11 & 5.16 & 1.62 & 0.97 & 0.37 & 1.09 \\
RomniStereo$^{*}_{64}$~\cite{romnistereo} & 27.77 & 13.73 & 9.38 & 2.10 & 5.42 & 3.83 & 1.24 & 0.76 & 0.30 & 0.95 \\
Geo-Omni$_{32}$ (Ours) & \second{21.16} & \second{10.14} & \second{6.97} & \best{1.58} & \second{4.50} & \second{2.65} & \second{1.04} & \second{0.70} & \second{0.24} & \second{0.81} \\
Geo-Omni$_{64}$ (Ours) & \best{19.56} & \best{9.18} & \best{6.38} & \second{1.59} & \best{4.36} & \best{2.37} & \best{0.93} & \best{0.58} & \best{0.23} & \best{0.78} \\ \hline

\multicolumn{11}{c}{\textbf{Finetuned on OmniHouse and Sunny}} \\ \hline
OmniMVS~\cite{omnimvs} & 50.28 & 22.78 & 15.60 & 3.52 & 7.44 & 21.09 & 4.63 & 2.58 & 1.04 & 1.97 \\
S-OmniMVS~\cite{S-omnimvs} & - & - & - & - & - & 6.99 & 1.79 & 0.97 & 0.42 & 1.06 \\
OmniMVS$^{+}$~\cite{omnimvs2} & 44.79 & 27.17 & 20.41 & 4.23 & 8.42 & 9.70 & 3.51 & 2.13 & 0.64 & 1.69 \\
MDP-Omni~\cite{mdpomni} & 29.53 & 14.05 & 9.12 & \second{1.96} & \second{5.08} & 5.61 & 2.19 & 1.50 & 0.44 & 1.15 \\
RomniStereo$_{32}$~\cite{romnistereo} & 34.32 & 19.76 & 14.22 & 2.81 & 6.47 & 6.02 & 2.49 & 1.73 & 0.49 & 1.31 \\
RomniStereo$_{64}$~\cite{romnistereo} & 29.84 & 16.21 & 11.28 & 2.26 & 5.60 & 5.28 & 2.22 & 1.51 & 0.42 & 1.14 \\
Geo-Omni$_{32}$ (Ours) & \second{23.78} & \second{12.20} & \second{8.70} & 2.03 & 5.19 & \second{2.82} & \second{1.12} & \second{0.74} & \second{0.25} & \second{0.85} \\
Geo-Omni$_{64}$ (Ours) & \best{20.61} & \best{9.91} & \best{6.94} & \best{1.68} & \best{4.55} & \best{2.36} & \best{0.96} & \best{0.64} & \best{0.23} & \best{0.78} \\
\bottomrule

\end{tabularx}

\begin{tabularx}{\textwidth}{@{}c|*{5}{N}|Z*{4}{N}|Z*{4}{N}@{}}
\toprule
\multirow{2}{*}{Model} &
\multicolumn{5}{c|}{Sunny} &
\multicolumn{5}{c|}{Cloudy} &
\multicolumn{5}{c}{Sunset} \\ \cline{2-16}
& \textgreater{}1$\downarrow$ & \textgreater{}3$\downarrow$ & \textgreater{}5$\downarrow$ & MAE$\downarrow$ & \makebox[0pt][c]{RMSE$\downarrow$} & \textgreater{}1$\downarrow$ & \textgreater{}3$\downarrow$  & \textgreater{}5$\downarrow$  & MAE$\downarrow$  & \makebox[0pt][c]{RMSE$\downarrow$}  & \textgreater{}1$\downarrow$  & \textgreater{}3$\downarrow$  & \textgreater{}5$\downarrow$  & MAE$\downarrow$  & \makebox[0pt][c]{RMSE$\downarrow$}  \\ \hline

\multicolumn{16}{c}{\textbf{Trained on OmniThings only}} \\ \hline
OmniMVS~\cite{omnimvs} & 27.16 & 6.13 & 3.93 & 1.10 & 3.07 & 18.85 & 5.89 & 3.72 & 1.08 & 2.94 & 17.99 & 6.08 & 3.85 & 1.09 & 3.02 \\
S-OmniMVS~\cite{S-omnimvs} & 17.19 & 6.03 & 3.89 & 1.11 & 3.60 & - & - & - & - & - & - & - & - & - & - \\
OmniMVS$^{+}$~\cite{omnimvs2} & 13.57 & 4.81 & \second{3.10} & 0.88 & 2.56 & 13.59 & \second{4.81} & \best{3.15} & 0.87 & 2.53 & 13.36 & 4.71 & \second{2.93} & 0.87 & 2.50 \\
MDP-Omni~\cite{mdpomni} & 12.72 & 4.97 & 3.26 & 0.79 & 2.62 & - & - & - & - & - & - & - & - & - & - \\
RomniStereo$_{32}$~\cite{romnistereo} & 12.28 & 5.59 & 3.79 & 0.80 & 2.68 & 11.86 & 5.08 & 3.44 & 0.75 & 2.50 & 12.30 & 5.45 & 3.48 & 0.78 & 2.67 \\
RomniStereo$_{64}$~\cite{romnistereo} & 11.25 & 5.30 & 3.59 & 0.75 & 2.57 & \second{10.97} & 5.03 & 3.44 & 0.73 & 2.47 & 10.94 & 4.99 & 3.29 & 0.72 & 2.56 \\
Geo-Omni$_{32}$ (Ours) & \second{10.51} & \second{4.64} & 3.21 & \second{0.69} & \second{2.42} & 11.24 & 4.86 & 3.42 & \second{0.72} & \second{2.43} & \second{10.50} & \second{4.45} & \second{2.93} & \second{0.66} & \second{2.26} \\
Geo-Omni$_{64}$ (Ours) & \best{8.95} & \best{4.19} & \best{2.91} & \best{0.62} & \best{2.32} & \improved{9.48}{13.6} & \best{4.48} & \second{3.17} & \best{0.64} & \best{2.26} & \improved{8.80}{19.6} & \best{3.86} & \best{2.51} & \best{0.57} & \best{2.08} \\ \hline

\multicolumn{16}{c}{\textbf{Finetuned on OmniHouse}} \\ \hline
RomniStereo$^{*}_{32}$~\cite{romnistereo} & 12.37 & 5.12 & 3.25 & 0.74 & 2.51 & 12.20 & 4.74 & 2.92 & 0.70 & 2.33 & 12.24 & 4.99 & 3.14 & 0.72 & 2.48 \\
RomniStereo$^{*}_{64}$~\cite{romnistereo} & 10.23 & 4.39 & \second{2.85} & 0.65 & \second{2.32} & 10.46 & 4.32 & \best{2.80} & 0.65 & 2.31 & 10.19 & 4.30 & \second{2.73} & 0.64 & \second{2.32} \\
Geo-Omni$_{32}$ (Ours) & \second{8.74} & \second{4.15} & 2.87 & \second{0.62} & 2.38 & \second{8.95} & \best{4.10} & \second{2.84} & \second{0.61} & \second{2.29} & \second{8.86} & \second{4.15} & 2.83 & \second{0.61} & 2.38 \\
Geo-Omni$_{64}$ (Ours) & \best{7.96} & \best{3.80} & \best{2.61} & \best{0.56} & \best{2.16} & \improved{8.75}{16.4} & \second{4.25} & 3.01 & \best{0.59} & \best{2.19} & \improved{7.78}{23.7} & \best{3.61} & \best{2.36} & \best{0.52} & \best{2.03} \\ \hline

\multicolumn{16}{c}{\textbf{Finetuned on OmniHouse and Sunny}} \\ \hline
OmniMVS~\cite{omnimvs} & 13.93 & 2.87 & 1.71 & 0.79 & 2.12 & 12.20 & 2.48 & 1.46 & 0.72 & 1.85 & 14.14 & 2.88 & 1.71 & 0.79 & 2.04 \\
S-OmniMVS~\cite{S-omnimvs} & 6.66 & 2.18 & 1.40 & 0.47 & 1.98 & - & - & - & - & - & - & - & - & - & - \\
OmniMVS$^{+}$~\cite{omnimvs2} & 7.48 & 3.57 & 2.42 & 0.57 & 2.42 & 7.29 & 3.38 & 2.30 & 0.54 & 2.31 & 7.82 & 3.60 & 2.42 & 0.58 & 2.36 \\
MDP-Omni~\cite{mdpomni} & 4.51 & \second{1.43} & \second{0.86} & 0.33 & 1.43 & 5.34 & 1.68 & \second{1.03} & 0.36 & 1.53 & 4.90 & \second{1.51} & \second{0.90} & 0.35 & 1.46 \\
RomniStereo$_{32}$~\cite{romnistereo} & 5.19 & 1.98 & 1.23 & 0.36 & 1.55 & 5.63 & 2.03 & 1.29 & 0.39 & 1.72 & 5.53 & 2.13 & 1.34 & 0.37 & 1.61 \\
RomniStereo$_{64}$~\cite{romnistereo} & 4.61 & 1.78 & 1.10 & 0.32 & 1.43 & 4.94 & 1.83 & 1.16 & 0.34 & 1.53 & 4.88 & 1.90 & 1.19 & 0.34 & 1.49 \\
Geo-Omni$_{32}$ (Ours) & \second{3.95} & 1.56 & 0.98 & \second{0.29} & \second{1.40} & \second{4.38} & \second{1.64} & \second{1.03} & \second{0.30} & \second{1.41} & \second{4.28} & 1.65 & 1.02 & \second{0.29} & \second{1.41} \\
Geo-Omni$_{64}$ (Ours) & \best{3.41} & \best{1.31} & \best{0.80} & \best{0.25} & \best{1.23} & \improved{3.64}{26.3} & \best{1.31} & \best{0.78} & \best{0.25} & \best{1.25} & \improved{3.61}{26.0} & \best{1.37} & \best{0.82} & \best{0.26} & \best{1.27} \\
\bottomrule

\end{tabularx}
}
\caption{Evaluation results on OmniThings, OmniHouse, Sunny, Cloudy and Sunset. All metrics show ``$\downarrow$'' where lower is better. Note that the $*$ marks the result reproduced by us using their open-source code, other reported numbers are from the corresponding original papers. The upward arrows denote the percentage improvement of our method compared with the baseline RomniStereo$_{64}$.}
\label{tab:benchmarks}
\end{table*}

\subsection{Dual-Evidence Recurrent Refinement}
\label{sec:fusion_refine}

\paragraph{Geometry-enhanced consistency initialization.}
Prior recurrent OSM methods fuse the four-view features into a pseudo reference-target pair for correlation~\cite{raft-stereo, romnistereo}. In contrast, we retain the four view-specific volumes and measure their consistency after MGC enhancement:
\begin{equation}
    \mathcal{C}_{\mathrm{var}}
    = \frac{1}{K}\sum_{i=1}^{K}
    \left(\widehat{\mathcal{S}}_i-\overline{\mathcal{S}}\right)^2,
    \quad
    \overline{\mathcal{S}}=\frac{1}{K}\sum_{i=1}^{K}\widehat{\mathcal{S}}_i .
\end{equation}
A lightweight 3D regularizer produces a cost curve whose softmax expectation initializes $d_0$, and depth-wise pooling constructs a four-level pyramid $\{\mathcal{P}^{(\ell)}\}_{\ell=0}^{3}$ for local lookup.

\paragraph{Global-local context conditioning.}
Pre-MGC volumes $\mathcal{S}_i$ retain local evidence, whereas post-MGC volumes $\widehat{\mathcal{S}}_i$ encode geometry-aware global context. After depth projection and cross-view aggregation, separate three-scale pyramids encode and fuse both sources into $\{\mathcal{F}^{(s)}\}_{s=1}^{3}$ to condition recurrent refinement.
This context complements matching consistency in occluded and ambiguous regions.

\paragraph{Hierarchical update.}
Following recurrent stereo refinement \cite{raft-stereo, romnistereo}, local cost-pyramid samples and $\{\mathcal{F}^{(s)}\}$ are fed to a three-level coarse-to-fine ConvGRU, which iteratively predicts residual updates $d_{t+1}=d_t+\Delta d_t$. A learned convex mask upsamples the final estimate to full resolution.

\subsection{Loss Function}

We supervise the initial and iterative inverse-depth index estimates using an L1 sequence loss:
\begin{equation}
    L = \|d_0-d_{\mathrm{gt}}\|_1
    + \sum_{t=1}^{M} w_t\|d_t-d_{\mathrm{gt}}\|_1,
\end{equation}
where $w_t$ assigns larger weights to later predictions following \cite{romnistereo}.

% !TeX root = ../main.tex

\section{Experiment}
\label{sec:experiment}

\subsection{Experiment Setup}
\label{sec:setup}
\textbf{Datasets and evaluation metrics.} Following previous works~\cite{sweepnet, omnimvs, omnimvs2, romnistereo}, we evaluate on five standard virtual omnidirectional stereo matching datasets: OmniThings, OmniHouse, Sunny, Cloudy, and Sunset.
OmniThings contains diverse 3D objects placed around a multi-fisheye camera rig, with models collected from ShapeNet~\cite{shapenet}. It provides 9,216 training samples and 1,024 test samples. OmniHouse provides 2,048 training samples and 512 test samples. Sunny, Cloudy, and Sunset each contain 700 training samples and 300 test samples under different weather and lighting conditions.
Under the established protocol~\cite{omnimvs, omnimvs2, romnistereo}, we report the percentage of pixels whose predicted inverse-depth indices deviate from ground truth by more than 1, 3, and 5 indices, together with Mean Absolute Error (MAE) and Root Mean Square Error (RMSE).

\textbf{Implementation and training details.} We use $D=192$ canonical inverse-depth bins and perform spherical sweeping at half resolution with $N=96$ hypotheses; learned convex upsampling restores the $160\times640$ output. The model is trained from scratch on OmniThings for 50 epochs and then fine-tuned on OmniHouse and Sunny for 20 epochs. Following RomniStereo~\cite{romnistereo}, we evaluate spherical feature widths of $C=32$ and $C=64$. Training uses eight NVIDIA A800 GPUs and AdamW~\cite{adamw} with a one-cycle schedule and a peak learning rate of $5\times10^{-4}$.

\subsection{Ablation Study}
\label{sec:ablation}
To demonstrate the effectiveness of each component of Geo-Omni,  we adopt RomniStereo~\cite{romnistereo} as our baseline and conduct ablation studies on OmniThings~\cite{omnimvs} dataset.

\textbf{MGC module}. To verify the effectiveness of our Multi-Level Global Context-Awareness (MGC) module, directly integrate the full module into the baseline, denoted as `MGC'. As shown in Tab.~\ref{tab:ablation_study}, MGC improves the baseline by 25.80\% on the $>$3 metric and 25.60\% on the $>$5 metric, highlighting the benefits of incorporating global context awareness. Within the full MGC module, several key components also play a critical role in overall performance. To demonstrate this, we conduct ablation experiments. First, we remove the camera token embedding from the full MGC module, denoted as `MGC (w/o Camera token)'. The results show that omitting the camera token reduces accuracy by 2.83\% on $>$1 metric, highlighting its importance. In addition, the multi-level fusion of global context is crucial for achieving a favorable balance between accuracy and efficiency. We evaluate a variant that performs context fusion at a single scale only, denoted as `MGC (w/o Multi-level)'. Compared to the full MGC module, this variant achieves similar accuracy on the RMSE metric but incurs 33.33\% higher inference time, demonstrating the efficiency advantage of our multi-scale fusion strategy.

\textbf{Matching evidence}.
Previous works typically construct correlation volume after collapsing the four views into pseudo reference and target representations. We instead compute variance on the MGC-enhanced four-view features. As shown in Tab.~\ref{tab:ablation_study}, replacing correlation with this consistency evidence, denoted as `MGC-Var', further improves accuracy by 4.29\% on the $>$1 metric.

\textbf{Context evidence}. The baseline method~\cite{romnistereo} forms a pseudo reference volume by adaptively weighting opposite views and samples it as recurrent context. Our full model instead encodes the pre-MGC local features and post-MGC contextualized features through separate convolutional pyramids, and fuses them at three scales to condition the recurrent gates. Compared with MGC-Var using reference context, this dual-evidence refinement improves the $>$3 metric from 5.52 to 5.02, a 9.06\% gain.

\textbf{Efficiency}. Our full model substantially improves accuracy over the baseline--y roughly 33\% on both $>$3 and $>$5 metrics--hile incurring higher inference cost. To demonstrate that these gains primarily stem from our algorithmic design rather than model size, we construct a lighter variant, Geo-Omni-mini, by reducing the number of global attention and GRU layers. As shown in Tab.~\ref{tab:efficiency}, Geo-Omni-mini achieves the same inference cost as the baseline, yet still improves the $>$1 and $>$3 metrics by 13.90\% and 13.30\%, respectively, validating both the effectiveness and efficiency of our approach. Additionally, we scale the model by increasing the number of global attention layers, denoted Geo-Omni-plus, which further improves performance. This highlights the scalability of our approach, making it suitable for downstream tasks requiring higher accuracy.

\subsection{Benchmark Performance}
\label{sec:bench}
Following previous works~\cite{omnimvs, omnimvs2, romnistereo}, we adopt a two-stage training and fine-tuning strategy to evaluate both in-domain and out-of-domain performance against SOTA methods. Prior methods typically train models solely on OmniThings and fine-tune them on OmniHouse and Sunny for evaluation. However, since our model incorporates Transformer-based components, the amount of training data plays a crucial role in fully activating its capacity. Therefore, we further analyze how the amount of training data affects both in-domain and cross-dataset generalization, including additional experiments under the fine-tuned on OmniHouse setting for a more comprehensive comparison. Quantitative comparisons with state-of-the-art methods are summarized in Tab.~\ref{tab:benchmarks}, and we analyze the results from the following three perspectives.

\textbf{In-domain fitting capability.} As shown in Tab.~\ref{tab:benchmarks}, when trained and tested on OmniThings, our method outperforms previous SOTA approaches by reducing the $>$3 metric from 7.52 to 5.02, achieving a 33.24\% improvement. When fine-tuned on OmniHouse and Sunny, our model achieves even greater gains. The $>$1 metric error on OmniHouse decreases from 5.28 to 2.36, representing a 55.3\% improvement over the best prior method. Similar improvements are also observed on the Sunny dataset, demonstrating the strong in-domain learning capability of our model. Qualitative comparisons in Fig.~\ref{fig:qualitative} show that our method accurately recovers scene geometry even under occlusions and severe distortions, significantly outperforming the baseline.

\textbf{Cross-dataset generalization}. As shown in Tab.~\ref{tab:benchmarks}, our model consistently outperforms others across all cross-domain evaluations, whether trained on OmniThings and tested on OmniHouse, or zero-shot transferred to the Cloudy and Sunset datasets. Notably, as highlighted by the percentage improvements marked with upward arrows in Tab.~\ref{tab:benchmarks} for the Cloudy and Sunset test sets, the generalization capability of our method improves substantially with more training data, which can be attributed to the data-driven nature of the MGC module. With increasingly diverse and abundant data, our method achieves over 26\% improvement in generalization compared with the baseline on both datasets, further demonstrating its scalability and robustness. As shown in Fig.~\ref{fig:generalization}, our method robustly recovers accurate depth and 3D structure in cross-dataset tests, particularly in challenging regions with fine structures, demonstrating strong generalization. The OmniHouse comparison in Fig.~\ref{fig:comparison_on_house} further shows that this structural consistency is preserved in depth and point-cloud reconstructions under heavy occlusion and distortion.

In summary, Geo-Omni consistently improves in-domain accuracy and cross-dataset generalization while maintaining a favorable accuracy--efficiency trade-off across model scales.

\subsubsection{Performance under Occlusion}
\label{sec:occlusion_eval}

To evaluate robustness under cross-view occlusions, we derive occluded and non-occluded regions from the ground-truth geometry and calibrated fisheye cameras, excluding geometrically ambiguous pixels. As shown in Tab.~\ref{tab:occlusion}, Geo-Omni consistently outperforms MDP-Omni and RomniStereo in both regions. Notably, compared with RomniStereo$_{64}$, Geo-Omni$_{64}$ reduces the $>1$ error, MAE, and RMSE by 33.3\%, 45.0\%, and 32.2\%, respectively, in occluded regions, demonstrating improved depth estimation accuracy under challenging cross-view occlusions.

\begin{table}[t]
\centering
\small
\setlength{\tabcolsep}{2pt}
\renewcommand{\arraystretch}{1.1}
\begin{tabular}{llccc}
\toprule
Region & Model & $>1\downarrow$ & MAE$\downarrow$ & RMSE$\downarrow$ \\
\midrule
\multirow{3}{*}{Occluded}
& MDP-Omni~\cite{mdpomni} & 26.08 & 2.33 & 5.41 \\
& RomniStereo$_{64}$~\cite{romnistereo} & 25.47 & 2.31 & 5.97 \\
& Geo-Omni$_{64}$ & \textbf{16.98} & \textbf{1.27} & \textbf{4.05} \\
\midrule
\multirow{3}{*}{Non-occluded}
& MDP-Omni~\cite{mdpomni} & 15.99 & 0.98 & 3.31 \\
& RomniStereo$_{64}$~\cite{romnistereo} & 15.87 & 0.91 & 3.36 \\
& Geo-Omni$_{64}$ & \textbf{10.34} & \textbf{0.80} & \textbf{2.86} \\
\bottomrule
\end{tabular}
\caption{Performance comparison under cross-view occlusion on the OmniThings test set. All models are trained on OmniThings and evaluated using identical geometry-derived region masks. Lower is better.}
\label{tab:occlusion}
\end{table}

\subsection{Real-world Result}
\label{sec:real}

To evaluate the real-world generalization capability of Geo-Omni, we investigate its sim-to-real transfer performance on real-world omnidirectional stereo sequences from OmniMVS~\cite{omnimvs}. In this zero-shot setting, models trained exclusively on synthetic data are directly deployed without any fine-tuning. We qualitatively compare our results against the baseline, RomniStereo~\cite{romnistereo}.

As illustrated in Fig.~\ref{fig:real}, Geo-Omni consistently produces sharper and more structurally coherent depth maps than RomniStereo, particularly in regions with fine details, complex geometries, or severe occlusions. While the baseline often yields discontinuous or blurred predictions in these challenging areas, Geo-Omni better preserves scene structure, demonstrating stronger zero-shot robustness. These results support its practical potential for real-world omnidirectional depth perception in unseen environments.

% !TeX root = ../main.tex

\section{Conclusion}
\label{sec:conclusion}
In this paper, we present Geo-Omni, a global-context-aware framework for omnidirectional stereo matching. Its Multi-Level Global Context-Awareness (MGC) module combines dense spatial-depth reasoning at multiple compact scales with hierarchical context propagation, yielding globally contextualized spherical representations. Geo-Omni then derives complementary matching and context evidence: a symmetric multi-view consistency cost on enhanced features initializes depth and supports local lookup, while global-local context conditions hierarchical recurrent updates. Experiments across five benchmarks demonstrate state-of-the-art overall accuracy and strong zero-shot generalization in diverse panoramic environments, highlighting the effectiveness and scalability of the proposed geometry-reasoning framework.

\appendix
\section*{Appendix}
% !TeX root = ../main.tex

\begin{figure*}[!t]
\centering
\includegraphics[width=1.0\linewidth]{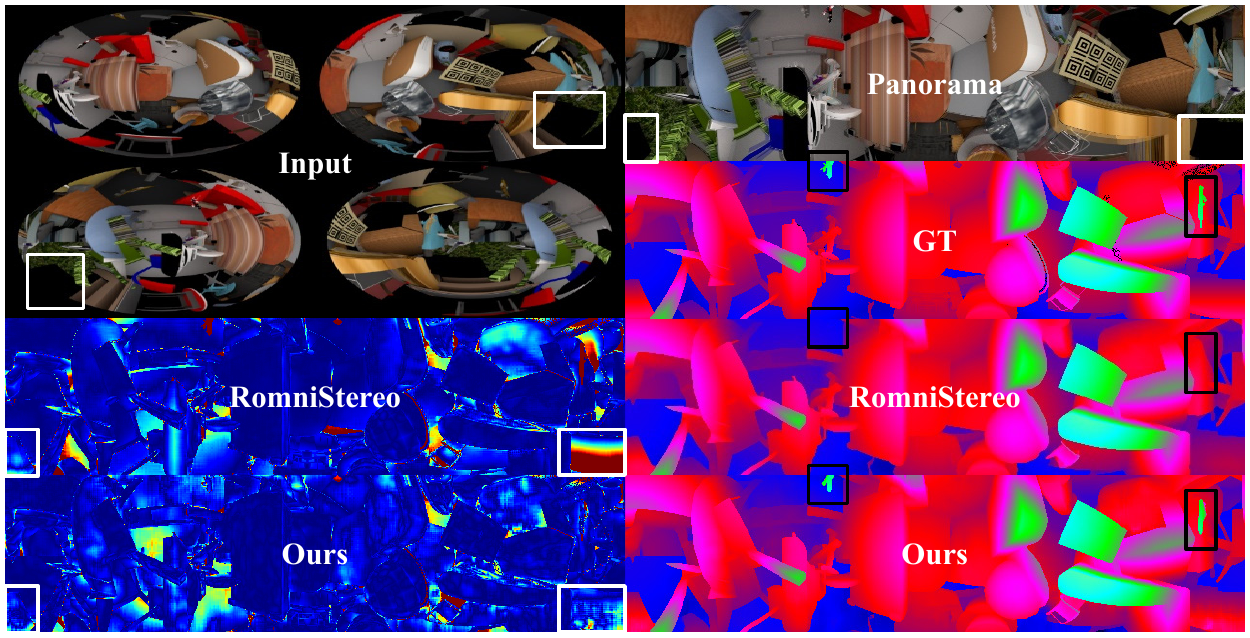}
\caption{Qualitative comparison in challenging regions. Left: fisheye inputs and error maps; right: panorama, ground truth, and inverse-depth predictions. Black boxes mark occluded and multiple-match regions, while white boxes mark seams. Geo-Omni exhibits more coherent structures and fewer visible seam artifacts than RomniStereo.}
\label{fig:supp_challenging}
\end{figure*}

\begin{table*}[!t]
\centering
{
\small
\renewcommand{\arraystretch}{1.05}
\setlength{\tabcolsep}{1.5pt}
\begin{tabular}{@{}l*{15}{c}@{}}
\toprule
\multicolumn{1}{c}{\multirow[c]{2}{*}{\textbf{Model}}} & \multicolumn{3}{c}{\textbf{OmniThings}} & \multicolumn{3}{c}{\textbf{OmniHouse}} & \multicolumn{3}{c}{\textbf{Sunny}} & \multicolumn{3}{c}{\textbf{Cloudy}} & \multicolumn{3}{c}{\textbf{Sunset}} \\
\cmidrule(lr){2-4}\cmidrule(lr){5-7}\cmidrule(lr){8-10}\cmidrule(lr){11-13}\cmidrule(lr){14-16}
& \textgreater{}1$\downarrow$ & MAE$\downarrow$ & RMSE$\downarrow$
& \textgreater{}1$\downarrow$ & MAE$\downarrow$ & RMSE$\downarrow$
& \textgreater{}1$\downarrow$ & MAE$\downarrow$ & RMSE$\downarrow$
& \textgreater{}1$\downarrow$ & MAE$\downarrow$ & RMSE$\downarrow$
& \textgreater{}1$\downarrow$ & MAE$\downarrow$ & RMSE$\downarrow$ \\
\midrule
OmniStereo~\cite{OmniStereo} & 47.261 & 3.340 & 6.897 & 9.923 & 0.578 & 1.466 & 10.217 & 0.694 & 2.492 & 9.768 & 0.679 & 2.432 & 9.919 & 0.689 & 2.500 \\
Geo-Omni (Ours) & \best{20.610} & \best{1.680} & \best{4.550} & \best{2.360} & \best{0.230} & \best{0.780} & \best{3.410} & \best{0.250} & \best{1.230} & \best{3.640} & \best{0.250} & \best{1.250} & \best{3.610} & \best{0.260} & \best{1.270} \\
\bottomrule
\end{tabular}
}
\caption{Additional quantitative comparison with OmniStereo on five test sets. OmniStereo is evaluated using its official code and weights, while Geo-Omni (Ours) is fine-tuned on OmniHouse and Sunny. Best results within each dataset are shown in boldface.}
\label{tab:omnistereo_comparison}
\end{table*}

\begin{table}[t]
\centering
\small
\setlength{\tabcolsep}{5pt}
\begin{tabular}{lc}
\toprule
Model & Reprojection inconsistency $\downarrow$ \\
\midrule
RomniStereo~\cite{romnistereo} & 0.0452 \\
Geo-Omni (Ours) & \textbf{0.0425} \\
\bottomrule
\end{tabular}
\caption{Photometric reprojection consistency on real-world OmniMVS. Lower is better.}
\label{tab:realworld_quantitative}
\end{table}

\section{Architecture and Reproducibility Details}
\label{sec:architecture_details}

\textbf{MGC configuration.}
The spherical feature volumes are processed at $1/2$ and $1/4$ scales relative to the MGC input. At both scales, each spatial-depth volume is evenly partitioned along each dimension into $4^3$ non-overlapping 3D subvolumes. Global attention is applied over all tokens within each subvolume without a local neighborhood mask. The contextualized subvolumes are then reassembled into the complete spherical layout, and the two-scale 3D encoder-decoder propagates and integrates information across subvolume boundaries. The full Geo-Omni model uses $C=64$, four attention heads, an FFN expansion factor of four, two attention layers at the $1/2$ scale, and four layers at the $1/4$ scale. Geo-Omni-mini uses $C=32$, two heads, an FFN expansion factor of two, one layer at $1/2$ scale, and two layers at $1/4$ scale. Geo-Omni-plus uses $C=64$, four heads, and six and twelve layers at the two scales, respectively. Dropout is set to zero.

\textbf{Cost lookup and recurrent update.}
The geometry-enhanced variance volume is regularized by 3D convolutions with channel progression $C\!\rightarrow\!32\!\rightarrow\!8\!\rightarrow\!1$. We construct a four-level cost pyramid by average pooling along the inverse-depth dimension. At each level, the updater samples a radius of four around the current estimate, yielding $4\times(2\times4+1)=36$ cost channels. The full and plus models use a three-level ConvGRU hidden pyramid, whereas the mini model uses one level. All models perform 12 recurrent iterations during training and evaluation.

\textbf{Training details.}
Let $D=192$ denote the canonical inverse-depth bins uniformly spanning $[q_{\min},q_{\max}]$. With a downsampling factor of two, both training and inference construct 96 spherical hypotheses at $80\times320$ resolution by selecting canonical indices $0,2,\ldots,190$. The recurrent estimator predicts a continuous index in this half-resolution coordinate; learned convex upsampling restores the $160\times640$ field and rescales the prediction by two to obtain the canonical index $\hat{k}\in[0,D-1]$. Its physical inverse depth and depth are recovered as $\hat{q}=q_{\min}+\hat{k}(q_{\max}-q_{\min})/(D-1)$ and $\hat{z}=1/\hat{q}$, respectively. Transformer parameters use half of the base learning rate, while the remaining modules use the peak learning rate $5\times10^{-4}$. We use AdamW, a one-cycle schedule, mixed-precision training, and a fixed random seed of 666.

\section{Geometry-derived Occlusion Regions}
\label{sec:occlusion_proxy}

Since the benchmark does not provide per-camera visibility annotations, we derive occlusion regions from the ground-truth geometry and calibrated fisheye cameras, excluding geometrically ambiguous pixels for conservative region-wise evaluation.

\paragraph{Visibility estimation.}
We reconstruct 3D surface points from the original $640\times320$ OmniThings ground truth as $X_p=z_pr_p$, where $z_p$ is the radial depth and $r_p$ is the corresponding unit spherical ray. The full panorama is used for reconstruction, while evaluation is restricted to the standard $160\times640$ center crop. We project the reconstructed points into each calibrated fisheye camera and construct per-view depth buffers through z-buffering. For each valid projection, we compute the relative depth discrepancy:
\begin{equation}
    \delta_{p,c} =
    \frac{\|Y_{p,c}\|_2-Z_c(u_{p,c})}
    {\max(Z_c(u_{p,c}),\epsilon)},
\end{equation}
where $Y_{p,c}$ is the point in camera coordinates, $u_{p,c}$ is its projected location, and $Z_c$ denotes the nearest radial depth. Projections are classified as visible when $|\delta_{p,c}|\leq\tau_v$ and occluded when $\delta_{p,c}\geq\tau_o$, with $\tau_o>\tau_v$. Projections with insufficient geometric support or ambiguous depth ordering are excluded.

\paragraph{Region selection.}
We consider GT-valid pixels with at least two projection-valid cameras and reliable visibility decisions in all such views. A pixel is classified as occluded if it is visible in at least one camera but occluded in another, and as non-occluded if it is visible in all projection-valid cameras. Pixels with uncertain visibility in any projection-valid camera are excluded. Since the panoramic GT represents only rig-visible surfaces, the derived regions serve as approximate occlusion annotations rather than exact visibility ground truth.

\section{Qualitative Comparison in Challenging Regions}
\label{sec:qualitative_comparison}

Figure~\ref{fig:supp_challenging} provides comparisons in challenging regions. These examples complement the full-image metrics in the main paper: the geometry-enhanced representation yields cleaner local error patterns and preserves more coherent object boundaries than the baseline.

\section{Comparison with OmniStereo}
\label{sec:omnistereo_comparison}

We additionally evaluate OmniStereo~\cite{OmniStereo} using its official code and weights on the same test splits. Table~\ref{tab:omnistereo_comparison} reports these results together with Geo-Omni$_{64}$ fine-tuned on OmniHouse and Sunny.

\section{Real-world Quantitative Evaluation}
\label{sec:realworld_quantitative}

Public dense-GT benchmarks under the same four-fisheye omnidirectional stereo setup remain limited, so the main paper reports real-world OmniMVS~\cite{omnimvs} results qualitatively. To provide additional quantitative evidence, we evaluate photometric reprojection consistency on OmniMVS as a proxy for geometric consistency. For each predicted panorama inverse-depth index, we back-project the corresponding 3D point and project it into all fisheye views with valid calibrated projections. Let $\mathcal{V}_p$ denote the valid camera set for panorama pixel $p$, and let $I_i(p)$ be the bilinearly sampled RGB value in camera $i$. For pixels with at least two valid views, we compute the minimum pairwise RGB $L_1$ inconsistency
\begin{equation}
\begin{aligned}
e_p &= \min_{i\ne j,\,i,j\in\mathcal{V}_p}
\frac{1}{3}\left\|I_i(p)-I_j(p)\right\|_1,\\
E_{\mathrm{reproj}} &= \frac{1}{|\mathcal{P}|}
\sum_{p\in\mathcal{P}} e_p.
\end{aligned}
\end{equation}
where $\mathcal{P}$ is the set of valid panorama pixels, and average $E_{\mathrm{reproj}}$ over the evaluated real-world sequences. Lower values indicate more consistent cross-view geometry. We use the same zero-shot setting as the qualitative experiment: both models are trained on synthetic data and directly applied to OmniMVS without fine-tuning. As summarized in Table~\ref{tab:realworld_quantitative}, Geo-Omni reduces the mean reprojection inconsistency from $0.0452$ for RomniStereo~\cite{romnistereo} to $0.0425$, corresponding to a $5.97\%$ reduction. This proxy does not replace dense-GT evaluation, but provides quantitative evidence that Geo-Omni preserves more consistent real-world geometry under sensor noise and imperfect calibration.

\section{Limitations}
\label{sec:limitations}

Public real-world datasets with dense ground-truth depth under the same four-fisheye configuration remain limited; our real-world validation therefore combines qualitative OmniMVS comparisons with the photometric reprojection-consistency proxy above. This proxy should not be interpreted as a substitute for dense-GT evaluation. Performance may still degrade under severe calibration errors, sensor noise, exposure differences, dynamic objects, or appearances not represented by the training data. In addition, the full model improves accuracy at a higher computational cost than RomniStereo; Geo-Omni-mini reduces this gap, but further deployment-oriented optimization is needed for resource-constrained platforms.

\FloatBarrier
{
    \small
    \bibliographystyle{ieeenat_fullname}
    \bibliography{references}
}

\end{document}